\documentclass[journal]{IEEEtran}

\usepackage{amsmath}
\usepackage{amssymb}
\usepackage[dvipsnames]{xcolor}
\usepackage{mathtools}
\usepackage{booktabs}
\usepackage{makecell} 
\usepackage{multirow}
\usepackage{enumitem}
\usepackage{hyperref}
\usepackage{dblfloatfix}

\usepackage{pdfpages}

\newcommand{\ba}{\boldsymbol{a}}
\newcommand{\bx}{\boldsymbol{x}}

\newcommand{\bz}{\boldsymbol{z}}

\newcommand{\journalf}[1]{\hfill {\color{Blue} \scriptsize (#1)}}

\begin{document}

\title{Confounder-Free Visual Grounding by Attributing Object Consequents Rather than Class Logits}

\author{Manuel~Welte,
        Andreas~Lutz,
        Farnoush~Rezaei~Jafari,
        and~Gr\'egoire~Montavon%
\thanks{M. Welte and A. Lutz are with BIFOLD\,--\,Berlin Institute for the Foundations of Learning and Data, 10587 Berlin, Germany, and the Institute for AI in Medicine, Charit\'e\,--\,Universit\"atsmedizin Berlin, 10115 Berlin, Germany.}%
\thanks{F. Rezaei Jafari is with BIFOLD\,--\,Berlin Institute for the Foundations of Learning and Data, 10587 Berlin, Germany, and the Machine Learning Group, Technische Universit\"at Berlin, 10587 Berlin, Germany.}%
\thanks{G. Montavon is with BIFOLD\,--\,Berlin Institute for the Foundations of Learning and Data, 10587 Berlin, Germany, and the Institute for AI in Medicine, Charit\'e\,--\,Universit\"atsmedizin Berlin, 10115 Berlin, Germany (Corresponding author, e-mail: gregoire.montavon@charite.de).}
}

\IEEEtitleabstractindextext{%
\begin{abstract}
Identifying the pixel-level visual features that define a class without spatial annotations remains a critical challenge. While explainability-based methods can derive heatmaps from image-level class predictions, these heatmaps often conflate genuine object features with spurious or contextual confounders exploited by the model. To overcome this conflation, we leverage an intuitive logical premise: the image class systematically entails a corresponding visual object---i.e., class implies object---whereas confounders co-occur only contingently. We propose to (1) search for a latent subspace and readout function that isolate the object by enforcing this antecedent--consequent relation across the available data, and (2) attribute the object consequent rather than the class logits---something we achieve robustly via Layer-wise Relevance Propagation (LRP). Our framework, termed Consequent-LRP, produces visual groundings purified of confounding patterns. Our approach outperforms competitors both qualitatively and in Relevance Rank Accuracy across all considered datasets and architectures. Furthermore, we show that our method's unique confounder-suppression capabilities can transfer to the task of full-extent object localization and serve as a reliable class-grounding reference for auditing ML models with minimal supervision.
\end{abstract}

}

\maketitle
\IEEEdisplaynontitleabstractindextext
\IEEEpeerreviewmaketitle

\section{Introduction}

\begin{figure*}[t!]
    \centering
    \includegraphics[width=.95\linewidth]{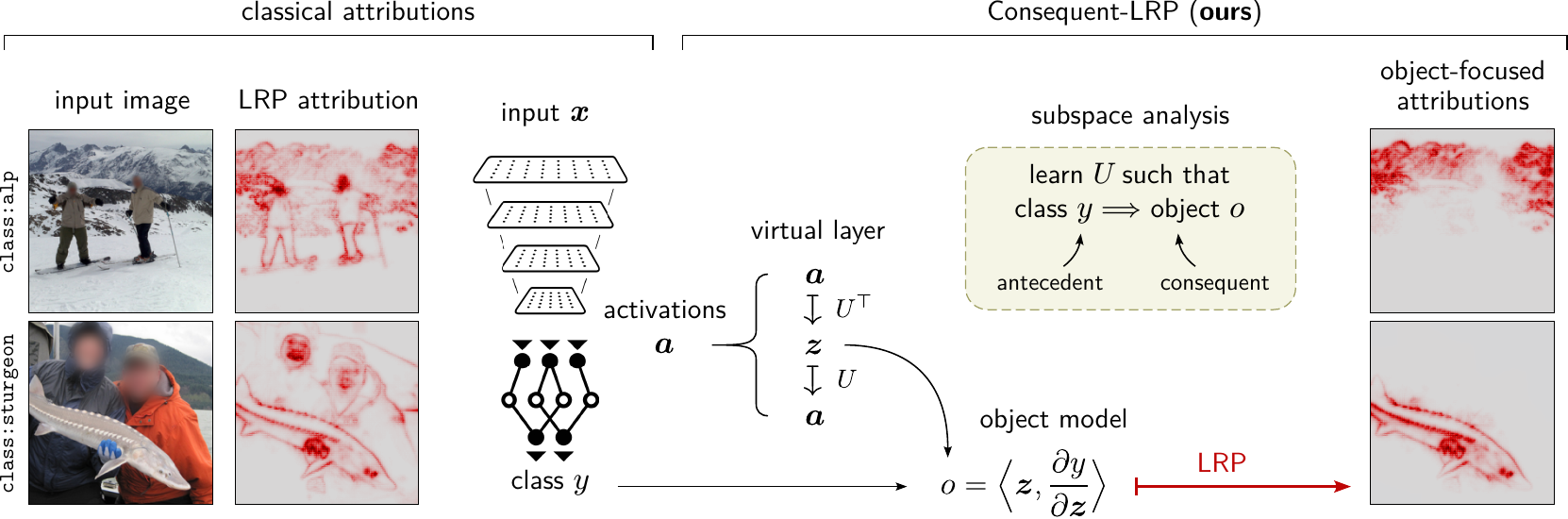} \medskip
    \caption{High-level depiction of our proposed Consequent-LRP framework for modeling objects entailed by class labels and grounding them visually. Our method can be conceptually decomposed into three steps. \textbf{Step 1:} A virtual layer is inserted at activations $\ba$ that keeps predictions $y$ intact while exposing a subspace representation $\bz$ to define an object model $o$. \textbf{Step 2:} A subspace analysis learns $U$ to maximize a measure of logical implication fulfillment ($\text{class } y \implies \text{object } o$). \textbf{Step 3:} The object consequent $o$ is attributed back to the input via LRP. The resulting explanations (right) cleanly isolate the target object (e.g., mountain peaks for \textit{alp} and the fish for \textit{sturgeon}), whereas classical class-logit attribution (left) incorporates co-occurring confounders such as people and faces.}
    \label{fig:intro}
\end{figure*}

% The field of visual grounding and its practical relevance
Pinpointing where a target class or outcome manifests within an image, autonomously and at the pixel level, is critical across diverse domains. In model refinement workflows, such spatial precision provides the sparsity priors needed for building more robust models \cite{Pahde2023, Bender2026Mitigating}. In medical research, it links clinical or molecular endpoints to fine-grained morphological patterns---such as mapping cardiovascular risk factors to retinal vascular structures \cite{Poplin2018} or gene expression profiles to localized tissue architectures in histopathology \cite{Binder2021}.

% Technical bottleneck: Dense vs. Weak Supervision + Clever Hans
Despite its practical importance, fine-grained visual grounding remains challenging. Approaches based on spatial supervision, such as bounding boxes or segmentation masks, are labor-intensive and susceptible to human annotation bias---for instance, conflating an object's spatial extent with its truly discriminative features. Explainable AI (XAI) \cite{Samek2021,BarredoArrieta2020} offers a unified, annotation-free methodological framework that starts with a machine learning (ML) prediction and traces it back through the architecture to the input features. However, ML models serve only as a surrogate for genuine visual evidence, as they frequently exploit dataset confounders and spurious correlations \cite{lapuschkin-ncomm19,Geirhos2020,chest-shortcuts}---the classic ``Clever Hans'' effect---to maximize their training objective. Consequently, the resulting visual heatmaps tend to conflate genuine class evidence with undesirable spatial confounders.

% Related mitigation strategies and the remaining gap
Recent advances take promising steps toward addressing these issues. Unsupervised concept discovery methods \cite{Zhang2021, Fel2023, Chormai2024} successfully extract interpretable semantic factors from internal representations, though they are not specifically designed for confounder removal. In parallel, interactive frameworks \cite{Bender2026Mitigating, SchramowskiSTBH20} demonstrate that human feedback can effectively steer models away from artifacts, yet they rely on extensive manual intervention and can inadvertently reintroduce annotator bias. Thus, achieving automated, confounder-free visual grounding without dense supervision remains an open challenge.

% Our approach conceptual
To overcome these limitations, we draw on an intuitive principle: while an image's class may correlate with incidental context, it fundamentally necessitates the presence of the core visual object that instantiates it. For example, a valid prediction for ``car'' entails the presence of the vehicle itself rather than an associated roadway; likewise, a clinical diagnosis entails the visual manifestation of the underlying pathology rather than peripheral hospital tags or imaging artifacts. We formalize this dependency through a systematic relation of entailment:
\begin{equation*}
\text{class} \implies \text{object},
\end{equation*}
where the class serves as the \textit{antecedent} and the target visual object as the \textit{consequent}. Crucially, this implication does not merely hold as an incidental co-occurrence within a subset of images, but persists invariantly across all instances of the class---unlike dataset-specific confounders or transient spurious cues.

% Our approach methodological
Methodologically, we cast visual grounding as discovering a latent subspace and associated readout function that isolate the target object by enforcing the symbolic implication $\text{class} \implies \text{object}$ globally across training samples. The resulting object-level readout can then be used in place of standard class logits in gradient- or propagation-based attribution pipelines, such as Layer-wise Relevance Propagation (LRP) \cite{Bach2015, Montavon2019}. This yields localized visual groundings that suppress spurious or contextual confounders. We term our framework \mbox{Consequent-LRP} (illustrated in Fig.~\ref{fig:intro}).

% Empirical performance of our approach
Through comprehensive qualitative and quantitative evaluations, our approach consistently improves visual grounding accuracy, outperforming established XAI baselines on two benchmark datasets (ImageNet and RSNA Chest X-ray) and across a variety of modern convolutional and Vision Transformer (ViT) architectures. Furthermore, we show that its confounder-suppression capabilities transfer effectively to the task of full-extent object localization---commonly studied under weakly supervised object localization (WSOL)---by preventing object delineation from leaking into co-occurring context. Finally, by measuring the divergence between our confounder-free class groundings and standard class-logit explanations, we can automatically identify the data or classes for which a model is likely to deploy ``Clever Hans'' strategies---establishing Consequent-LRP as a reliable reference for auditing ML models with minimal supervision.

\section{Related Work}

We structure our discussion of the related work around two core areas: post-hoc and architecture-driven visual evidence localization, and structured concept-based interpretability within latent representations.

\subsection{Visual Evidence Localization Without Spatial Supervision}

This research area encompasses a variety of methods that aim to identify pixels or image regions functionally associated with target classes or visual concepts without requiring explicit spatial annotations. The absence of ground-truth bounding boxes or segmentation masks is often driven either by high annotation costs or by a deliberate methodology to avoid introducing human spatial bias.

% Post-hoc attribution
A prominent category of methods that produce visual groundings without spatial supervision is post-hoc feature attribution, spanning cooperative game-theoretic formulations such as Shapley values~\cite{Strumbelj2014, Lundberg2017}, path-integral gradient methods~\cite{Sundararajan2017}, and Layer-wise Relevance Propagation (LRP)~\cite{Bach2015, Montavon2019}. Similarly, Grad-CAM~\cite{Selvaraju2020} operates post-hoc by projecting gradients onto intermediate convolutional grids, though its spatial resolution remains bounded by the coarse feature map. However, these approaches explain standard vision architectures---models optimized purely for discriminative accuracy rather than spatially disentangled feature grounding---and are therefore susceptible to incorporating spurious or contextual confounders. Addressing this limitation from a backpropagation perspective, Pruned-LRP~\cite{YanezSarmiento2024} introduces dynamic pruning during relevance propagation to suppress attribution to diffuse background artifacts and improve overall spatial selectivity. In contrast, Consequent-LRP addresses deconfounding by operationalizing the $\text{class} \implies \text{object}$ entailment relation, which also covers cases where the target object is non-sparse or the confounders are spatially sparse.

% Restructuring for higher faithfulness
Approaching the problem from the architecture or training objective itself, intrinsically interpretable designs such as B-cos networks~\cite{Bohle2022, Bohle2024} modulate latent activations via cosine alignment between incoming features and weight vectors, yielding a computational graph that is sparser and easier to attribute pixel-wise. In parallel, architectures can be structurally constrained to limit intermediate spatial entanglement, deferring global aggregation to the final layer to simplify attribution and improve localization~\cite{Zhou2016, brendel2019approximating, Pinheiro2015, Ilse2018}. While these architectural modifications improve attribution faithfulness to the model's decision, they still explain the raw class logit; by contrast, Consequent-LRP explicitly disentangles the invariant visual object from spurious or contextual confounders.

% Weakly-supervised object localization
Finally, weakly supervised object localization (WSOL) methods target full-extent object delineation by exploiting internal spatial layouts (extending CAM-based layouts~\cite{Zhou2016, CAMBack}) and incorporating dedicated mechanisms to increase spatial coverage. Within this paradigm, separation-based methods~\cite{Meng2021, BAS} introduce foreground-background separation losses to suppress background leakage and expand coverage beyond the most discriminative parts. Pursuing similar objectives, Transformer-based methods~\cite{SAT_ICCV, CDTR_journal} leverage patch-token interactions and auxiliary localization heads. In contrast, Consequent-LRP operates post-hoc on existing models (e.g., pretrained classifiers or vision-language models) without requiring architectural extensions or retraining with new losses. Moreover, rather than pursuing full-extent masks, Consequent-LRP extracts confounder-suppressed discriminative cues. The latter are central to modern scientific discovery pipelines~\cite{Poplin2018, Binder2021} and directly support model auditing, as we illustrate in Section~\ref{section:auditing}.

\subsection{Structured Concept-Based Interpretability}

% Supervised concept discovery
A parallel line of research aims to decompose model predictions into modular, human-interpretable representations. Early supervised approaches, most notably Testing with Concept Activation Vectors (TCAV)~\cite{Kim2018InterpretabilityTCAV}, project neural activations onto pre-defined directional vectors learned from concept-labeled exemplars. These concept-based explanations essentially summarize decision strategies across heterogeneous datasets into structured tabular representations, facilitating model auditing and the mitigation of Clever Hans strategies~\cite{Anders2022}.

% Unsupervised concept discovery & Dictionary Learning
Moving beyond predefined concept datasets, frameworks such as Concept Relevance Propagation (CRP)~\cite{Achtibat2023} focus on concepts inherently encoded in the data distribution and network weights. To address the distributed and polysemantic nature of latent representations, subsequent works incorporate unsupervised subspace decomposition, clustering, and sparse dictionary learning~\cite{Vielhaben2023, Chormai2024, Huben2024, Li2026}, making concept-based attribution increasingly powerful for scientific discovery~\cite{Haque2026}. Expanding beyond isolated atomic features, other methods model structured dependencies between latent representations, such as attributing representation-layer dot products to bilinear feature interactions~\cite{Eberle2022}.

% Positioning our work
In contrast to existing frameworks that rely on supervised concept dictionaries or unconstrained unsupervised subspace clustering, our approach searches for a grounded symbolic structure: a \emph{logical implication} from class to object, where the target object is modeled as a subspace projection. By explicitly identifying subspaces that satisfy this directional entailment, our framework isolates invariant object-level representations without requiring auxiliary concept annotations or manual intervention. Furthermore, by quantifying the divergence between class-level and object-level attributions, our method provides an intrinsic, automated mechanism for diagnosing spurious feature reliance directly from the model's learned representation.

\section{Proposed Consequent-LRP Method}

This section introduces our visual grounding framework. We begin in Section~\ref{section:entailment} by formalizing and justifying the entailment assumption at the core of our approach. Section~\ref{section:method} then demonstrates how this concept is operationalized through a three-step procedure combining restructuring, subspace analysis, and explainable AI. Section~\ref{section:hyperparameters} discusses the different hyperparameters and their roles. Finally, Section~\ref{section:object_subgraph} adapts the approach to modern deep architectures.

\subsection{Entailment from Class to Object}
\label{section:entailment}

The core assumption underpinning our method is that a target class entails the presence of its constitutive object. Formally, this implication establishes the class as the \emph{antecedent} and the target object as the \emph{consequent}:
\begin{equation}
\text{class} \implies \text{object}
\label{eq:implication}
\end{equation}
This assumption is naturally justified from an annotator's perspective by considering its logical contraposition, where the negation of the consequent entails the negation of the antecedent ``$\neg\,\text{object} \implies \neg\,\text{class}$''. In other words, the absence of the target object serves as a strict disqualifying criterion, preventing an annotator from assigning the corresponding class label even when prominent confounding cues are present. This intuition can be verified through a counterfactual thought experiment on the factual scenes in Fig.~\ref{fig:intro}. In the top image, if the alpine terrain were counterfactually removed or occluded, the scene could no longer be classified as \emph{alp}, regardless of the skiers present in the foreground. Similarly, in the bottom image, counterfactually removing the sturgeon would immediately disqualify the label \emph{sturgeon}, irrespective of the persistent human subjects that strongly co-occur with it.

\subsection{Operationalizing the Entailment Relation}
\label{section:method}

Our Consequent-LRP method operationalizes this entailment to derive a practical and label-efficient framework for capturing the object (i.e.,\ the implication's consequent) and its pixel-level grounding. The method requires (1) a \textit{batch of input samples} $\{\bx_n\}_{n=1}^N \subset \mathbb{R}^D$, each labeled or predicted as belonging to class $c$ (the antecedent in Eq.~\eqref{eq:implication}), with $N$ large enough to learn a robust model of entailment; and (2) a \textit{trained neural network} implementing the mapping
\begin{equation*}
\bx \mapsto \ba \mapsto y,
\end{equation*}
where $\bx$ is the input image, $\ba$ is an intermediate activation vector, and $y \in \mathbb{R}$ is the logit for class $c$. Consequent-LRP proceeds in three steps---illustrated graphically in Fig.~\ref{fig:intro}---which we detail below:
\begin{description}
\item[Step 1 (decomposing the decision via a virtual layer)] Following \cite{Chormai2024, Vielhaben2024ExplainableLayers}, we decompose the intermediate representation $\ba$ onto an orthogonal basis composed of a fixed-dimensional subspace $U$ (with orthonormal basis vectors as columns) and its orthogonal complement $\widetilde{U}$. Operationally, this corresponds to inserting a function-preserving \emph{virtual layer}
\[
\bx \mapsto \ba \mapsto \binom{\bz}{\widetilde{\bz}} \mapsto \ba \mapsto y
\]
defined by the projections $\bz = U^\top \ba$, $\widetilde{\bz} = \widetilde{U}^\top \ba$, and the reconstruction $\ba = U\bz + \widetilde{U}\widetilde{\bz}$, which leaves the network's forward mapping unchanged while exposing the subspace representation $\bz$. Assuming for simplicity that the subnetwork $\ba \mapsto y$ implements a positively homogeneous mapping of degree one, Euler's theorem and the chain rule yield the exact decomposition:
\begin{equation}
y = \Big\langle \ba, \frac{\partial y}{\partial \ba} \Big\rangle =  \underbrace{\Big\langle\bz, \frac{\partial y}{\partial \bz}\Big\rangle}_{\displaystyle \phantom{O}o\phantom{O}}
+
\underbrace{\Big\langle \widetilde{\bz}, \frac{\partial y}{\partial \widetilde{\bz}}\Big\rangle}_{\displaystyle \phantom{O}\widetilde{o}\phantom{O}}
\label{eq:objectmodel}
\end{equation}
In Eq.~\eqref{eq:objectmodel}, the first term $o$ isolates the portion of the model's decision evidence flowing through the object subspace $U$ (the consequent), whereas the complementary term $\widetilde{o}$ captures evidence from context and spurious correlates. While we write gradients $\partial y / \partial \bz$ and $\partial y / \partial \widetilde{\bz}$ for notational simplicity, they are replaced in practice by robustified response vectors computed via LRP (cf.\ \cite{Montavon2019, Chormai2024}).

\smallskip

\item[Step 2 (learning the object subspace)] Enforcing the implication relation ``$\text{class} \implies \text{object}$'' can be achieved directly on the quantities appearing in Eq.~\eqref{eq:objectmodel}. Specifically, we express this implication through the threshold condition:
\begin{equation}
\forall_n:~(y_n \geq 0) \implies (o_n \geq \tau)
\end{equation}
The antecedent $y_n \geq 0$ is readily fulfilled for most $n$ by selecting instances $\bx_1,\dots,\bx_N$ specifically from the target class. By entailment, the consequent clauses should also be systematically fulfilled across these instances, i.e.\ $o_n \geq \tau$ for most $n$. Relying on relaxed conditions rather than a universal quantifier allows us to tolerate occasional constraint violations, which we detail in Section~\ref{section:hyperparameters}. We then look for an object representation that minimizes constraint violations, a problem we formulate as the subspace search:
\begin{equation}
U^\star = \arg\max_{U} \big\{\operatornamewithlimits{softmin}_n \{o_n\}\big\},
\label{eq:softmin-objective}
\end{equation}
where the $\operatorname{softmin}$ function acts as the threshold $\tau$. Specifically, we instantiate $\operatorname{softmin}$ as an $f$-mean with $f(t) = \exp(-\beta t)$, where $\beta > 0$ interpolates between the hard minimum ($\beta \to \infty$) and the arithmetic mean ($\beta \to 0^+$). Having defined the optimization objective, the object subspace can be extracted in various ways, such as alternating gradient ascent and orthonormalization steps.

\smallskip

\item[Step 3 (grounding the consequent using LRP)] Once an optimal subspace $U^\star$ has been extracted, the consequent (i.e.\ the object) can be written for a given instance as:
\begin{equation}
o^\star = \Big\langle \bz^\star, \frac{\partial y}{\partial \bz^\star} \Big\rangle, \quad \text{with } \bz^\star = U^{\star\top}\ba.
\end{equation}
By holding the gradient $\partial y / \partial \bz^\star$ constant---e.g.\ using PyTorch's \texttt{.detach()} function---the object score $o^\star$ becomes a linear function of the virtual layer's activations $\bz^\star$. It can therefore be attributed back to the input pixels through the virtual layer using existing techniques such as LRP:
\begin{equation}
R = \operatorname{LRP}(o^\star; \bx)
\label{eq:lrp}
\end{equation}
The resulting relevance map $R$ shares the dimensions of the input image $\bx$ and can be rendered as a heatmap quantifying each pixel's contribution to the modeled object $o^\star$.
\end{description}

\begin{figure}[t!]
\centering
\includegraphics[width=.9\linewidth]{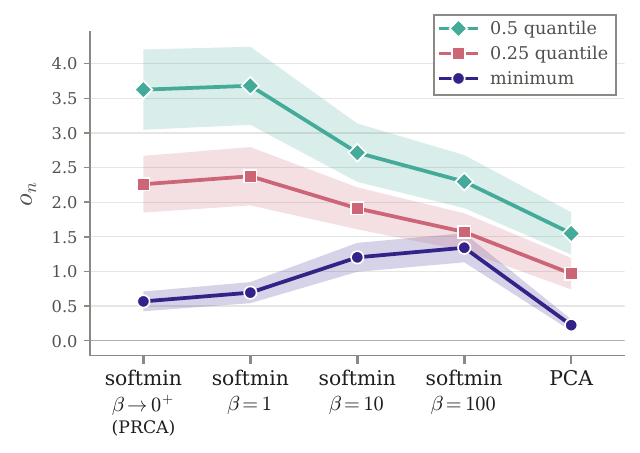}

\caption{Comparison of lower quantiles of the object score ($o_n$) across subspace extraction methods. Results are computed over $30$ validation samples per class across $20$ randomly sampled ImageNet classes on a pretrained VGG-16 network, using activations from the 11th convolutional layer (post-ReLU). Curves and shaded regions show the mean and standard error across classes for the $0.5$ quantile, $0.25$ quantile, and minimum. The remaining setup is identical to that in Section~\ref{section:experiments}. The stiffness parameter $\beta$ in the softmin objective governs a trade-off between raising the strict minimum and increasing the lower quantiles.}
\label{fig:violin_invariance}
\end{figure}

\subsection{Effect of Hyperparameters}
\label{section:hyperparameters}

Our method involves several hyperparameters: the choice of layer $l$ at which to build the object subspace model, the dimensionality $d$ of the subspace, the choice of an LRP backbone (serving both to build the object response model and to ground the object pixel-wise), and the stiffness parameter $\beta \in [0,\infty]$. A low value of $\beta$ effectively robustifies the subspace against instances violating the implication property. Such instances fall into two categories:
\begin{enumerate}
\item \textit{Incorrect antecedents}, where the class label occurs without the matching object. These instances can arise from simple labeling errors or from few-class classification, where one is forced to select among unfitting classes.
\item \textit{Irretrievable consequents}, where the object cannot be well decoded from the latent representation.
\end{enumerate}
The effect of the parameter $\beta$ is illustrated in Fig.\ \ref{fig:violin_invariance}, where large values of $\beta$, focusing on raising the minimum object evidence, fail to lift higher evidence quantiles. On a more technical level, taking the limit $\beta \to 0^+$ reduces Eq.\ \eqref{eq:softmin-objective} to maximizing the quadratic form $\operatorname{tr}(U^\top \mathbb{E}[\ba (\partial y / \partial\ba)^\top] U)$. Maximizing this objective subject to orthogonality is equivalent to calculating the $d$ leading eigenvectors of the symmetrized activation-response cross-moment matrix, a procedure known as PRCA \cite{Chormai2024}, and whose solution can be computed efficiently via power iteration.

\subsection{Extension to Multi-Layer Object Models}
\label{section:object_subgraph}

\begin{figure*}[t!]
\centering
\includegraphics[width=.8\textwidth]{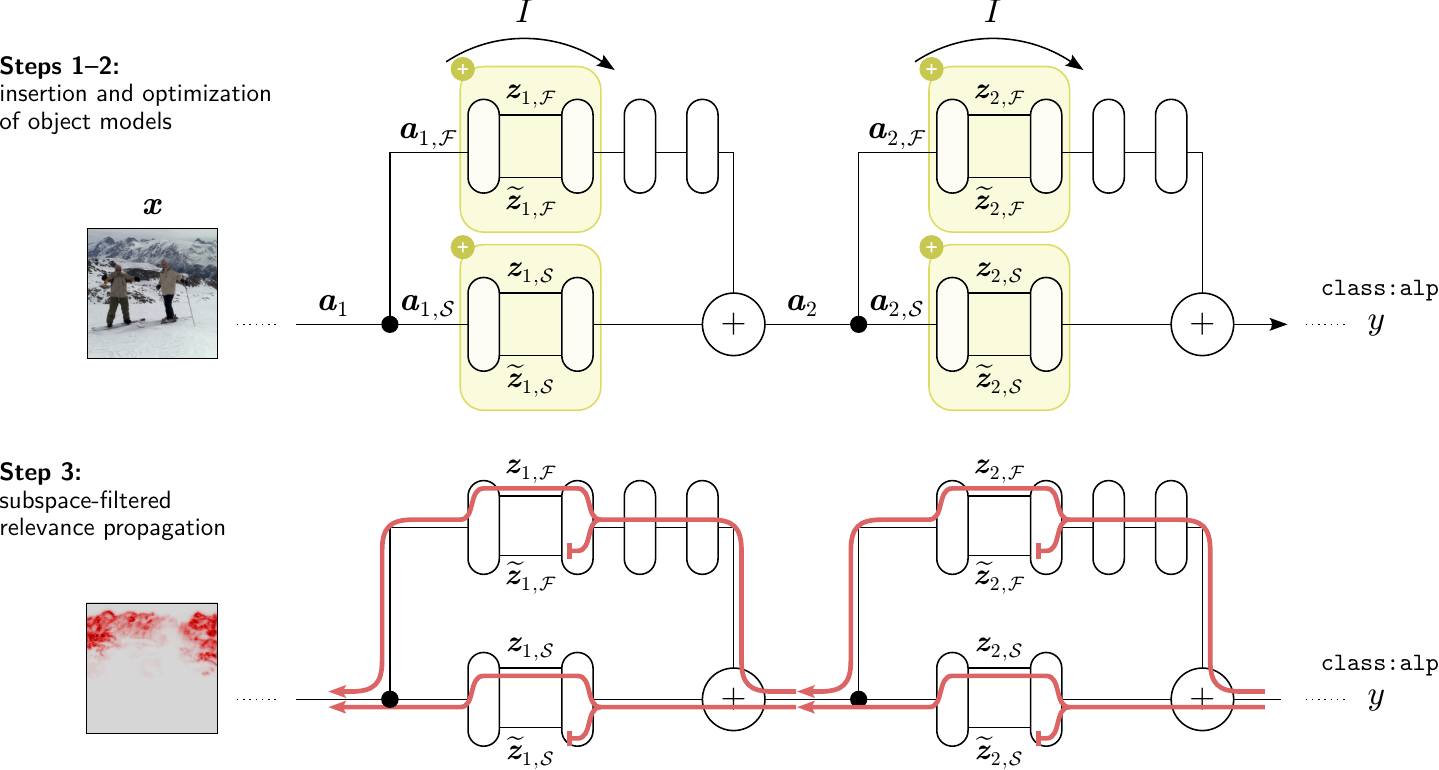}
\caption{Graphical depiction of Consequent-LRP applied to an advanced neural network model featuring multiple blocks with skip connections. Virtual layers capturing object features are constructed at each layer and within each branch, ensuring a balanced representation of the skip and feature branches. Explanation proceeds by reverse-propagating class evidence, and discarding signals that pass through the non-object subspaces.}
\label{fig:resnet}
\end{figure*}

Modeling an object using a single layer implicitly assumes that its representation can be linearly disentangled from other features at one optimal depth. In practice, this assumption can break down due to polysemanticity, where individual network components encode multiple features in superposition to maximize capacity~\cite{Bereska2024}. As a result, a subspace at any single layer captures the object only approximately. Moreover, in residual architectures such as ResNet and ViT, successive blocks read from and write to a shared residual stream, allowing the object representation to be distributed across multiple layers of a given resolution stage.

In this section, we demonstrate how the methodology described in Section~\ref{section:method} can be extended to produce selective and stable cross-layer object models. Specifically, we consider multiple layers $l = 1, \dots, L$ within a given resolution stage, where each layer is further decomposed into multiple branches $k \in \mathcal{K}$ representing, e.g.,\ the feature extraction path and the residual path. Mathematically, we represent this structure as a collection of indexed activation vectors $\ba_{l,k}$, with $l = 1, \dots, L$ indexing layers and $k \in \mathcal{K}$ indexing branches.

For each activation vector $\ba_{l,k}$, we insert a virtual layer parameterized by an object subspace $U_{l,k}$ and its orthogonal complement $\widetilde{U}_{l,k}$:
\begin{align}
\binom{\bz_{l,k}}{\widetilde{\bz}_{l,k}} &= \binom{U_{l,k}^\top}{\widetilde{U}_{l,k}^\top} \ba_{l,k}, \\
\ba_{l,k} &= \big( U_{l,k} ~ \widetilde{U}_{l,k} \big) \binom{\bz_{l,k}}{\widetilde{\bz}_{l,k}}.
\end{align}
This yields the layer- and branch-specific object models
\begin{equation}
o_{l,k} = \Big\langle \bz_{l,k}, \frac{\partial y}{\partial \bz_{l,k}} \Big\rangle,
\end{equation}
which can be optimized with respect to $U_{l,k}$ following the same criterion as in Eq.\ \eqref{eq:softmin-objective}. We illustrate this construction for a ResNet-type architecture in Fig.~\ref{fig:resnet} (top), where each layer splits into a skip connection $\mathcal{S}$ and a feature extraction branch $\mathcal{F}$. Inserting a virtual layer (shown in yellow) on each branch and optimizing its associated subspace provides the graphical backbone needed to run filtered LRP backward passes (cf.\ \cite{Achtibat2023,Chormai2024}). During relevance propagation, we retain relevance in the object subspace $\bz_{l,k}$ and discard relevance in its orthogonal complement $\widetilde{\bz}_{l,k}$ (Fig.\ \ref{fig:resnet}, bottom). This allows us to progressively isolate the object representation from confounders, layer after layer, to obtain an object-focused, pixel-wise attribution.

\section{Experimental Evaluation}
\label{section:experiments}

We have proposed Consequent-LRP, a visual grounding method that attributes the object entailed by the class prediction (the consequent) rather than the raw class logit itself. We now validate our method by benchmarking its ability to localize object features against a range of existing post-hoc explanation techniques.

\begin{figure*}[t!]
\centering
\includegraphics[width=\linewidth]{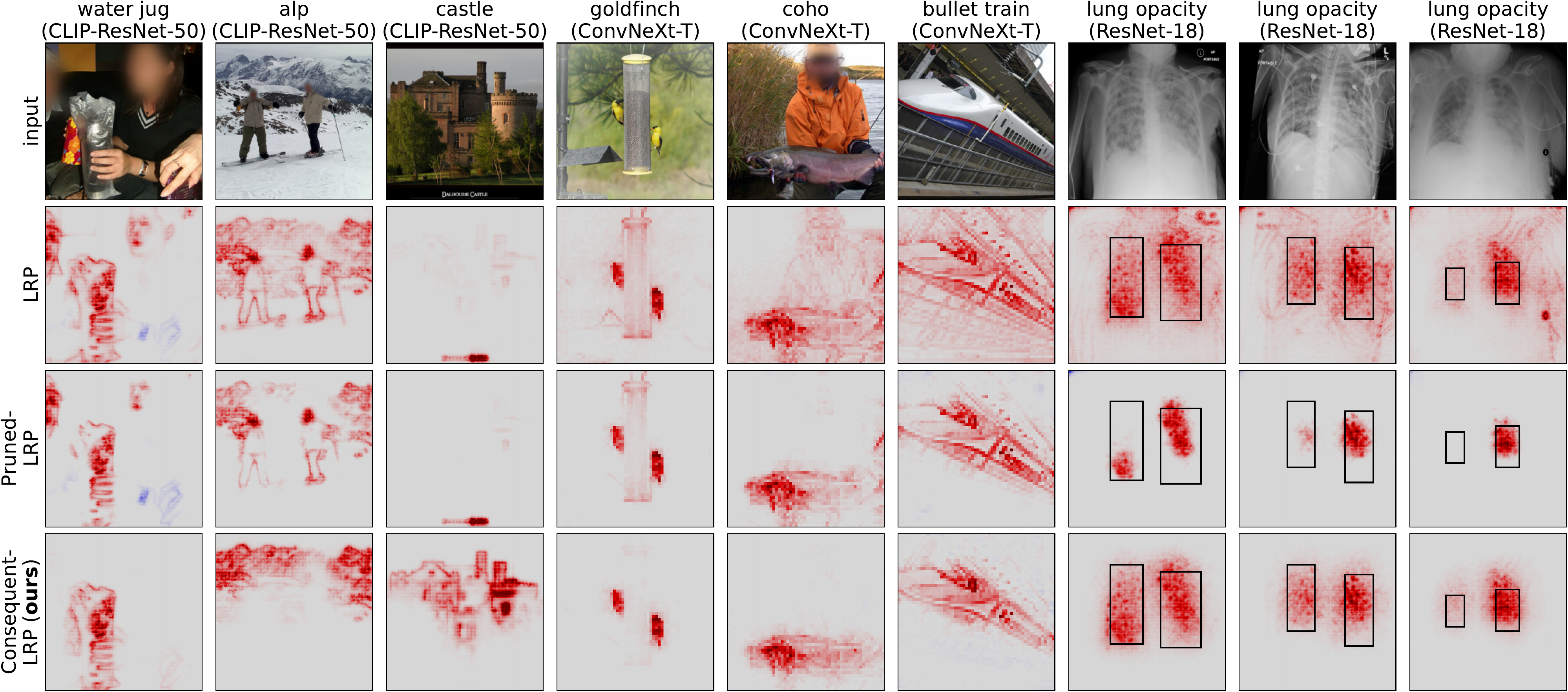}
\caption{Qualitative comparison of explanations produced by LRP, Pruned-LRP, and Consequent-LRP across various image classes and ML models. Pruned-LRP's $p$ parameter is selected within its operational regime to maximize RRA@$k$ (Eq.~\ref{eq:rra}); all other settings are as in Section~\ref{section:models-datasets}. We observe the distinct capability of our method to produce sparse explanations stripped of confounders, such as preserving the object `alp' while removing the foreground skiers in the second column. Black boxes in the medical examples denote ground-truth pathology annotations. Positive and negative contributions are shown in red and blue, respectively, with all heatmaps normalized to unit $\ell_4$ norm. Faces in the input images are blurred for display purposes only.}
\label{fig:heatmaps_overview}
\end{figure*}

\subsection{Datasets, Models, and Baselines}
\label{section:models-datasets}

% Datasets
We evaluate our approach on two image classification datasets with ground-truth spatial annotations. The first dataset, ImageNet \cite{imagenet}, is a large-scale benchmark for natural image classification containing over 1.2 million training images across 1,000 classes. Its validation set contains 50,000 images with bounding boxes for all instances, as well as pixel-level segmentation masks for a subset denoted as ImageNet-S \cite{imagenet-S}. Examples from this dataset are subject to a standard preprocessing pipeline (resizing the shorter side to $256$~px, followed by a $224 \times 224$ center crop and normalization) before presenting them to an ML model. The second dataset, RSNA~\cite{Shih2019}, comprises frontal chest radiographs from the NIH ChestX-ray14 collection, split into 26,684 training and 3,000 test images, where radiologists' bounding boxes around lung opacities indicative of pneumonia serve as our ground-truth object annotations. Images from this dataset are resized to $224 \times 224$ and normalized prior to inference.

% Models
For the ImageNet dataset, we evaluate our approach on a collection of publicly available pretrained models, including ResNet \cite{ResNet} and VGG \cite{simonyan2015deepconvolutionalnetworkslargescale} models provided by the \emph{torchvision} library, as well as ConvNeXt \cite{convnext} and Vision Transformer (ViT) \cite{vit} models from the PyTorch Image Models (\emph{timm}) library \cite{rw2019timm}. For all attribution methods evaluated on ViT backbones, patch-token attributions are reshaped into a spatial grid and bilinearly upsampled to the input resolution. To extend our experiments beyond purely discriminative models, we additionally evaluate our method on the weakly supervised CLIP-ResNet-50 model \cite{Radford2021}, where class predictions are computed from the cosine similarity between the image and its class label in the embedding space. On the RSNA dataset, we fine-tune three ImageNet-pretrained models from the ResNet and VGG families (see Supplementary Note A for training details).

% Baseline methods and parameters
We consider a selection of post-hoc explanation-based baselines that are commonly used for visual grounding, including Gradient$\times$Input (G$\times$I), Integrated Gradients (IntGrad) \cite{Sundararajan2017}, SmoothGrad \cite{Smilkov2017}, Grad-CAM \cite{Selvaraju2020} and Finer-CAM \cite{finer-cam} (whose internal spatial attribution maps are bilinearly upsampled to input resolution), Layer-wise Relevance Propagation (LRP) \cite{Bach2015}, and the recently proposed \mbox{Pruned-LRP} \cite{YanezSarmiento2024}. Pruned-LRP performs an LRP-based backward pass while propagating only through neurons whose relevance exceeds a given threshold, thereby yielding sparser heatmaps. Because Pruned-LRP requires specifying a pruning-strength parameter $p$ (the fraction of relevance that is pruned in every layer), we sweep over $p \in \{0.01, 0.02, \dots, 0.5 \}$ and report the best performance observed on the evaluation set. Information regarding hyperparameter configurations for each baseline, including the LRP propagation rules for each model, is provided in Supplementary Note B.

% Consequent-LRP parameters
For Consequent-LRP, we set the same propagation rules as in the LRP baselines (both to compute robust gradients for subspace estimation and to compute the final attribution). Each object subspace constructed by Consequent-LRP has fixed dimensionality set to $d=1$ for all models. To address ViT-specific interpretability challenges caused by high-magnitude, semantically uninformative artifact tokens~\cite{registersViT}, we exclude outlier tokens (and their gradients) from the object subspace computation. Specifically, for ViT-S and ViT-B, we filter out any token whose $\ell_2$-norm exceeds the 95th percentile of token norms within the current batch. Object subspaces are estimated from the remaining patch tokens only---the class token is excluded from subspace construction, and its gradient is not subject to subspace filtering.

Consequent-LRP subspaces are optimized with hyperparameter $\beta \rightarrow 0^+$, which reduces the subspace extraction to an eigenvalue problem (cf.\ Section \ref{section:hyperparameters}). The layers at which object subspaces are extracted for each model are specified in Supplementary Note C.  
Prior to subspace estimation, we center activations and gradients across spatial positions for each image independently to prevent the estimated subspace from being dominated by class-unrelated baseline activations. To construct Consequent-LRP subspaces for a given ImageNet class, we utilize all validation data without segment annotations (we reserve the latter for subsequent quantitative evaluation), amounting to at most $50$ images per class. On the RSNA dataset, we construct the Consequent-LRP subspaces once from $50$ randomly sampled training images with lung opacity and apply them to all evaluated test images.

\subsection{Qualitative Results}

We first analyze the explanations produced by Consequent-LRP qualitatively. Fig.~\ref{fig:heatmaps_overview} compares these explanations against classical LRP and Pruned-LRP across a diversity of images and classes. Starting with the leftmost ImageNet examples, we observe that classical LRP heatmaps associate the target class with a mix of object features, confounders, and spurious correlations, such as faces in the \emph{water jug} and \emph{coho} examples, environmental cues in the \emph{goldfinch} and \emph{bullet train} examples, foreground skiers in the \emph{alp} example, or a textual watermark in the \emph{castle} example. Consequent-LRP consistently removes the confounding patterns present in the original LRP explanation, transforming what is essentially a reflection of a specific model's prediction strategy into a reliable tool for localizing true class evidence.

The \emph{alp} example distinctly illustrates how Consequent-LRP's capabilities go beyond explanation sparsification as performed by Pruned-LRP. Here, Consequent-LRP explicitly suppresses the skiers rather than the mountain background, correctly capturing that the class \emph{alp} implies the alpine terrain rather than the skiers. The same occurs in the \emph{castle} example, where Consequent-LRP discards the spatially compact textual watermark at the bottom in favor of the spatially broader castle structure.

Moving to the rightmost examples of Fig.~\ref{fig:heatmaps_overview}, depicting chest X-ray scans with lung opacities, we observe that the LRP heatmaps are scattered across the scan. LRP evidence for the class \emph{lung opacity} extends well beyond the diseased region and spuriously incorporates the chest contour as well as annotation artifacts. As in the ImageNet case, these confounding patterns vanish in the Consequent-LRP heatmaps, which nonetheless maintain broad coverage of the ground-truth bounding boxes for lung opacity.

\subsection{Quantitative Evaluation} 

To evaluate our method quantitatively, we leverage the spatial annotations available for each dataset as proxies for ground-truth relevant features. On the ImageNet dataset, we use the pixel-level ImageNet-S~\cite{imagenet-S} segmentation masks associated with the target class, which we resize and crop to the same $224 \times 224$ format as the input images, resulting in a dataset of 10,732 validation images with non-empty masks. We subsequently dilate the masks by $5$~pixels to ensure coverage of the object contours; these masks form a superset of the ground-truth relevant features. For the RSNA dataset, which lacks segmentation masks, we use the ground-truth bounding boxes as the target object region instead. Images are resized to $224 \times 224$ with boxes rescaled accordingly, and we evaluate on the 1,069 test images that contain lung opacities and whose largest bounding box covers at least $1\%$ of the image.

As an evaluation metric, we consider the Relevance Rank Accuracy (RRA)~\cite{Arras_etal_RRA}, designed to assess the alignment between explanation heatmaps and a ground-truth mask indicating visual evidence. In practice, because the available spatial ground truth is a superset of the true class-relevant features, the original RRA metric needs to be modified to allow partial object coverage. Let $M$ denote the binary ground-truth spatial mask indicating the occupancy of the class-consequent object, with pixel-wise footprint $n = \langle M, 1 \rangle$, and let $\widehat{M}_{k}$ denote the binary mask marking the $k$ pixels with the highest relevance scores in the heatmap. Allowing $k$ to be chosen freely lets us define the $\mathrm{RRA}@k$ metric as the alignment between the two masks:
\begin{equation}
    \mathrm{RRA}@k = \frac{\langle M, \widehat{M}_{k} \rangle}{\min(n,k)}.
    \label{eq:rra}
\end{equation}
For the special case where $k$ is fixed to $n$, this metric reduces to the original RRA metric~\cite{Arras_etal_RRA}. Instead, allowing $k < n$ when $n$ is large addresses our main objective of relaxing the coverage requirement. Additionally, choosing $k > n$ for small objects provides slack for the identification of very small targets. In our experiments, we fulfill these desiderata by choosing the square-root schedule
\begin{equation}
    k = \sqrt{n \cdot \mathbb{Q}_{0.1}[n]},
\end{equation}
rounded up to the nearest integer, where $\mathbb{Q}_{0.1}[n]$ denotes the $10$th percentile of object footprint sizes across the evaluated images. This choice sets $\mathbb{Q}_{0.1}[n]$ as the crossover scale ($k = n$) separating small objects that benefit from slack from large objects that require only partial coverage.

Considering the broader range of spatial localization metrics, we favor $\mathrm{RRA}@k$ over alternative metrics such as Relevance Mass Accuracy (RMA)~\cite{Arras_etal_RRA} or Intersection over Union (IoU)~\cite{everingham2010pascal_iou}, as RMA is sensitive to nonlinear monotonic transformations of attribution scores---which are hard to harmonize across methods---whereas IoU requires selecting a binarization threshold. We also refrain from extending our evaluation protocol to perturbation-based metrics such as pixel-flipping, insertion, or deletion~\cite{Samek2017,Petsiuk2018}, as they primarily measure explanation faithfulness to the model (including its reliance on confounders) rather than spatial alignment with ground truth.

\begin{table*}[t!]
\smallskip
\centering \small
\medskip
\caption{Benchmarking our approach against common attribution methods across different models trained on the ImageNet and RSNA datasets. We report the RRA@$k$ ($\uparrow$) metric, where higher values indicate attributions more consistent with ground-truth object annotations. Best results are in bold; second-best are underlined. Note that CAM-based methods and all evaluations on ViT models produce pixel-level maps via bilinear upsampling of internal spatial or token-level attributions.}
{
\makebox[\textwidth][c]{
\begin{tabular}{lccccccccc}\toprule 
Dataset\,/\,Model &
\makecell{G$\times$I\\~\\~} &
\makecell{IntGrad\\\cite{Sundararajan2017}\\~} &
\makecell{\!\!SmoothGrad\!\!\\\cite{Smilkov2017}\\~} &
\makecell{\!\!Grad-CAM\!\!\\\cite{Selvaraju2020}\\~} &
\makecell{\!\!Finer-CAM\!\!\\\cite{finer-cam}\\\journalf{CVPR 2025}} &
\makecell{LRP\\\cite{Montavon2019}\\~} &
\makecell{\!\!Pruned-LRP\!\!\\\cite{YanezSarmiento2024}\\\journalf{ECML 2024}} &
\makecell{\!\!Consequent-\!\!\\LRP\\\textbf{(ours)}} &
\makecell{max.\\std. err.} \\
\midrule
{\itshape ImageNet}\,/ \\
~~~ResNet-18      & 0.562 & 0.596 & 0.728 & 0.820 & 0.732 & 0.802 & \underline{0.836} & \textbf{0.863} & $\pm$0.003 \\
~~~ResNet-34      & 0.547 & 0.593 & 0.729 & 0.834 & 0.746 & 0.814 & \underline{0.855} & \textbf{0.869} & $\pm$0.003 \\
~~~VGG-16         & 0.590 & 0.637 & 0.741 & 0.773 & 0.723 & 0.721 & \underline{0.799} & \textbf{0.864} & $\pm$0.002 \\
~~~ConvNeXt-T     & 0.510 & 0.512 & 0.684 & 0.842 & 0.803 & 0.874 & \underline{0.888} & \textbf{0.911} & $\pm$0.003 \\
~~~ConvNeXt-S     & 0.484 & 0.506 & 0.611 & 0.865 & 0.829 & 0.869 & \underline{0.886} & \textbf{0.909} & $\pm$0.003 \\
~~~CLIP-ResNet-50 & 0.492 & 0.562 & 0.633 & 0.784 & 0.679 & 0.824 & \underline{0.841} & \textbf{0.883} & $\pm$0.003 \\
~~~ViT-S          & 0.625 & 0.614 & 0.794 & 0.815 & 0.656 & 0.889 & \underline{0.891} & \textbf{0.896} & $\pm$0.003\\
~~~ViT-B          & 0.446 & 0.583 & 0.594 & \underline{0.886} & 0.812 & 0.755 & 0.756 & \textbf{0.898} & $\pm$0.003 \\
\midrule
{\itshape RSNA}\,/ \\
~~~ResNet-18      & 0.277 & 0.296 & \underline{0.452} & 0.265 & 0.273 &  0.344 & 0.431 & \textbf{0.516} & $\pm$0.011 \\
~~~ResNet-34      & 0.271 & 0.282 & \underline{0.483} & 0.400 & 0.392 & 0.370 & \underline{0.483} & \textbf{0.502} & $\pm$0.010 \\
~~~VGG-16         & 0.336 & 0.381 & 0.452 & 0.468 & 0.469 & 0.445 & \underline{0.485} & \textbf{0.501} & $\pm$0.010 \\
\bottomrule
\end{tabular}
}
}
\label{table:bbox_iou}
\end{table*}

\begin{table*}[b!]
\centering
\small
\caption{Ablation analysis of Consequent-LRP on ImageNet models. We ablate one component at a time while holding all others fixed and report the resulting RRA@$k$ ($\uparrow$).  Best results are in bold; second-best are underlined. Dashes (---) indicate settings that are not applicable to the respective architecture. Bottom-most and top-most refer to the layers of the considered stage closest to the input and to the output, respectively.}
\begin{tabular}{lccccccc}
\toprule
\multirow{2}{*}{Model}
&
\multirow{2}{*}{\makecell{Consequent-\\LRP\\\textbf{(ours)}}}
& \multicolumn{3}{c}{Ablating subspace method}
& \multicolumn{3}{c}{Ablating subspace placement}\\
\cmidrule(lr){3-5}
\cmidrule(lr){6-8}  
  & 
  & \makecell{PRCA\\$\rightarrow$PCA}
  & \makecell{PRCA\\$\rightarrow$random}
  & \makecell{without\\centering}
  & \makecell{only bottom-most\\ layer}
  & \makecell{only top-most\\ layer}
  & \makecell{without\\ splitting}\\
   
\midrule
ResNet-18       & \underline{0.863} & 0.717 & 0.566 & 0.846 & 0.823 & 0.807 & \textbf{0.866} \\
ResNet-34 & \textbf{0.869} & 0.822 & 0.537 & 0.849 & 0.843 & 0.816 & \underline{0.868} \\
VGG-16          & \textbf{0.864} & 0.795 & 0.592 & 0.849 & \underline{0.861} & 0.837 & --- \\
ConvNeXt-T      & \textbf{0.911} & 0.875 & 0.576 & \underline{0.887} & 0.876 & 0.875 & 0.875 \\
ConvNeXt-S & \textbf{0.909} & 0.872 & 0.572 & \underline{0.881} & 0.871 & 0.870 & 0.874 \\
CLIP-ResNet-50  & \textbf{0.883} & 0.838 & 0.588 & 0.853 & 0.841 & 0.840 & \underline{0.882} \\
ViT-S & 0.896 & 0.796 & 0.567 & 0.873 & \textbf{0.898} & \underline{0.897} & 0.893 \\
ViT-B & 0.898 & 0.831 & 0.609 & \textbf{0.925} & 0.808 & 0.743 & \underline{0.903} \\
\bottomrule
\end{tabular}
\label{tab:ablation}
\end{table*}

\smallskip

Table~\ref{table:bbox_iou} reports our quantitative evaluation results, comparing each method via the RRA@$k$ metric across various ImageNet and RSNA models. Across all considered model--dataset settings, Consequent-LRP outperforms existing baselines, typically by margins well beyond the standard error. These substantial RRA@$k$ gains over the closest competitors corroborate our qualitative findings in Fig.~\ref{fig:heatmaps_overview}---in particular, our method's ability to go beyond simple sparsification to reliably separate the target object from confounders. Examining the baselines further, robust attribution pipelines (e.g., gradient smoothing, CAM, and LRP) and their derivatives yield substantial improvements over simpler gradient-based approaches, motivating our choice to use LRP as the attribution backbone of our method. Moreover, the class-contrastive method Finer-CAM does not consistently improve upon standard Grad-CAM and remains below the strongest non-contrastive baseline across all evaluated settings, suggesting that contrastive attribution alone is insufficient for effective confounder suppression.

When examining the effect of the underlying architecture on Consequent-LRP's ability to reliably localize class evidence, we find that modern convolutional networks based on ConvNeXt outperform earlier designs such as VGG-16 or ResNet, while maintaining a spatially high-resolution grounding that pure ViT approaches lack due to tokenization. We note that RRA@$k$ scores are not entirely comparable between ConvNets and ViTs: the bilinear upsampling used to post-process patch-level ViT attributions introduces a strong spatial smoothing prior that favors covering the interior of a segment rather than pinpointing its most discriminative components---a distinction that RRA@$k$ evaluated against full-object segmentation masks cannot capture. A comprehensive assessment must therefore also rely on qualitative inspection, or else require ground-truth annotations that more precisely isolate regions of high discriminative evidence.

\subsection{Ablation and Sensitivity Analyses}

We perform an ablation study to assess the impact of individual algorithmic components in our Consequent-LRP framework---specifically, the subspace extraction method and the layer locations where subspaces are constructed. Table~\ref{tab:ablation} reports RRA@$k$ obtained when removing each component individually while keeping the rest of the framework intact, isolating each component's contribution to overall performance.

The first set of ablation experiments investigates the subspace extraction step itself, assessing the impact of centering prior to subspace estimation and of optimizing the PRCA objective---which incorporates model responses---rather than relying on standard PCA or random orthogonal subspaces. PRCA consistently outperforms these alternative subspace construction methods, underscoring the importance of leveraging model responses to isolate object-relevant features (cf.~Eq.~\eqref{eq:objectmodel}). Centering also improves the average performance across models by preventing the subspace from being dominated by the mean activation offset rather than object-discriminative variations.

The second set of ablation experiments verifies the necessity of the multilayer object model extensions developed in Section~\ref{section:object_subgraph}—namely, constructing subspaces at each layer rather than a single layer within the selected resolution stage, and fitting two separate subspaces per layer (one for the feature branch $\ba_{l,\mathcal{F}}$ and one for the skip branch $\ba_{l,\mathcal{S}}$). Specifically, we first ablate the multilayer subspace construction in favor of building subspaces at a single layer, either at the bottom-most or at the top-most layer in the given resolution stage. We then ablate the skip/feature splitting mechanism in favor of treating $\ba_{l,\mathcal{S}}$ and $\ba_{l,\mathcal{F}}$ as the same representation. We observe in Table~\ref{tab:ablation} that each ablation causes a drop in the average performance across models compared to our proposed multilayer, split-branch formulation. For 6 of the 7 architectures with skip connections (all but ViT-S), performance drops substantially when subspaces are extracted at a single layer. In contrast, for VGG-16, which has no skip connections, a single layer at the start of the stage nearly matches the multi-layer model (0.861 vs. 0.864). This is consistent with object information being distributed across layers when they share a common residual stream. The benefit of the splitting strategy also depends on the architecture: it has minimal impact on ResNet and ViT architectures but yields substantial gains on ConvNeXt, and is therefore needed for consistently strong localization across all evaluated architectures.

\begin{figure}[t!]
\centering
\includegraphics[width=\linewidth]{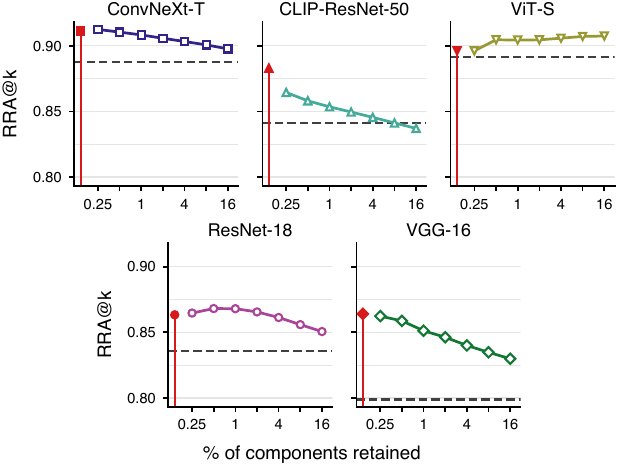}
\caption{For a selection of ImageNet models, we compare RRA@$k$ ($\uparrow$) over various choices of the subspace dimension hyperparameter. Dashed horizontal lines show the performance of the strongest baselines; red vertical lines indicate the RRA@$k$ achieved by our dimensionality heuristic, which trivially consists of always setting $d=1$.} 
\label{fig:sensitivity_d}
\end{figure}

\begin{figure*}[t!]
\centering
\includegraphics[width=.9\linewidth]{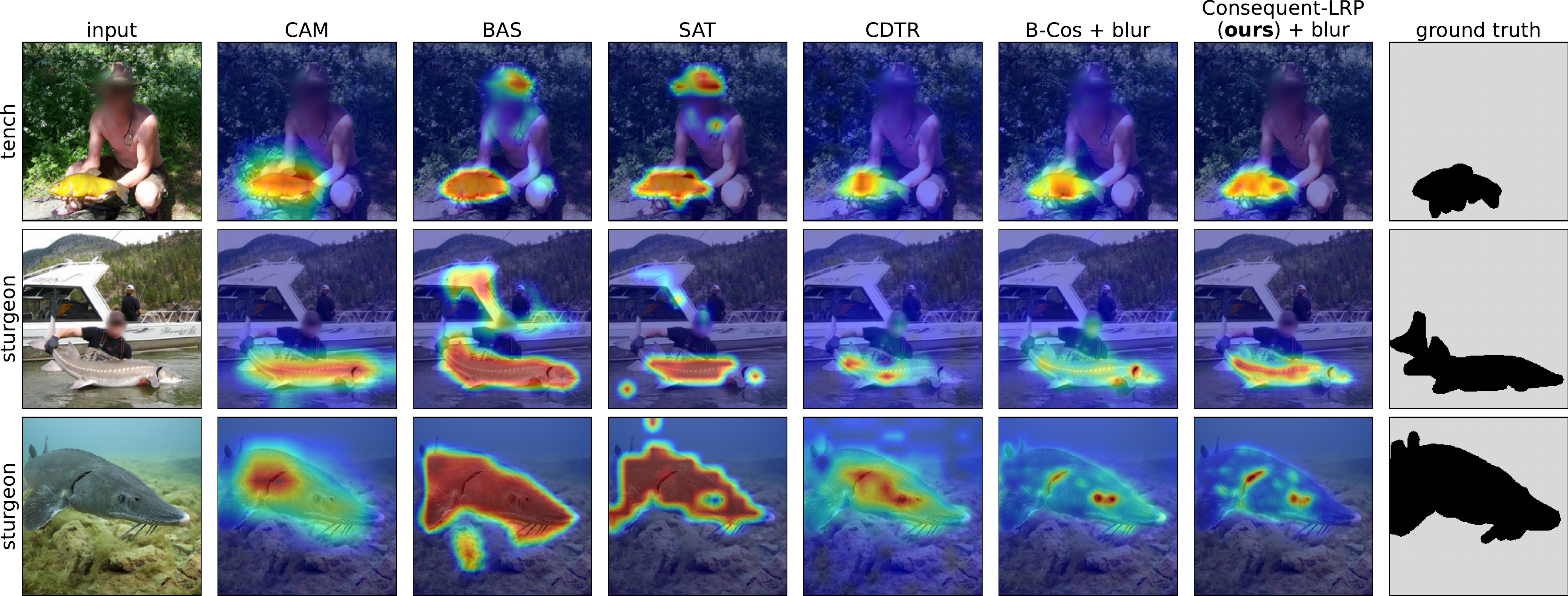}
\caption{Qualitative comparison between Consequent-LRP (ConvNeXt-S backbone) and several WSOL and XAI-based localization baselines. Contribution scores are rectified and rendered using the jet colormap. Consequent-LRP effectively suppresses background and co-occurring context leakage (e.g., human faces or boats in the top two rows) and excels on smaller objects, while prioritizing discriminative parts over exhaustive coverage on large objects (bottom row). Faces in the input images are blurred for display purposes only.}
\label{fig:wsol_comparison}
\end{figure*}

Finally, in Fig.~\ref{fig:sensitivity_d}, we evaluate our heuristic of fixing the subspace dimension to $d=1$ by comparing it against retaining larger percentages of latent components (i.e., higher values of $d$). Across all convolutional architectures, $d=1$ achieves highly competitive RRA@$k$ scores, only marginally outperformed by model-specific hyperparameter tuning. Furthermore, maintaining a low-dimensional subspace is necessary for high RRA@$k$ in these models, as we observe steady performance degradation when more components are retained. This supports our hypothesis that the object consequent to the class is inherently low-dimensional in latent space, whereas increasing $d$ beyond what is necessary risks confounding features leaking into the object subspace. The only exception to this phenomenon is the ViT-S model, which benefits from a significantly larger object subspace, suggesting a more distributed object representation.

\section{From Visual Grounding to Object Localization}
\label{section:wsol}

Object localization—predicting bounding boxes or segmentation masks—is a foundational task for applications ranging from delineating tumors in medical imaging to robotic manipulation. Weakly supervised object localization (WSOL)~\cite{Zhou2016,CAMBack,BAS,SAT_ICCV,CDTR_journal} tackles this task efficiently by recovering object extents using only image-level class labels, avoiding costly spatial annotations. Although WSOL and explanation-based visual grounding are related at a high level, their objectives differ in critical ways: whereas WSOL seeks comprehensive coverage of an entire object (e.g., localizing a fish's full body, fins, and tail), grounding isolates only the discriminative features needed to distinguish its class (such as a species-specific fin pattern or head shape). In this section, we show that although Consequent-LRP targets discriminative evidence rather than full coverage, its distinct background suppression capabilities can also serve the WSOL setting.

To demonstrate this, we evaluate our method against representative WSOL baselines from the literature: Class Activation Maps (CAM)~\cite{CAMBack}, Background Activation Suppression (BAS)~\cite{BAS}, Spatial-Aware Token (SAT)~\cite{SAT_ICCV}, and CLIP-Driven Transformer (CDTR)~\cite{CDTR_journal}. We also include the self-interpretable B-cos model~\cite{Bohle2024} as a pixel-level attribution baseline. We pair Consequent-LRP with a pretrained ConvNeXt-S backbone, which visually delivers a favorable trade-off between background suppression and object coverage. As a minimal adaptation of Consequent-LRP and B-cos to the WSOL setting, we smooth their resulting pixel-wise heatmaps using a Gaussian filter ($\sigma=4$), converting fine-grained evidence scores into spatially contiguous object regions.

Exemplary localization heatmaps produced by each method are shown in Fig.~\ref{fig:wsol_comparison} for increasing object sizes. On large objects, Consequent-LRP concentrates on the most discriminative parts within the object---a property inherited from LRP attribution, which quantifies the contribution of individual pixels to the object evidence. By contrast, for smaller objects, the entire object typically contributes to this evidence, leading Consequent-LRP to highlight the entire object while our method's inherent deconfounding mechanism excels at preventing background leakage.

To quantitatively validate these visual insights, we adopt the pixel-level average precision (PxAP)~\cite{pxAPwsol} metric commonly used in WSOL benchmarks, which evaluates whether the highest-scored pixels predict the segmentation masks. To avoid rewarding methods whose foreground--background separation occurs only in degenerate heatmap regimes, we censor thresholds in the intervals $(0, 0.05)$ and $(0.95, 1)$. Details of the evaluation procedure are provided in Supplementary Note D.

\begin{table}[t!]
	\centering
	\small
	\setlength{\tabcolsep}{5pt}
	\renewcommand{\arraystretch}{1.05}
	\caption{Evaluation of Consequent-LRP in the WSOL setting. Localization performance (PxAP $\uparrow$) is compared against dedicated WSOL baselines and the XAI-based B-cos method on the ImageNet validation set across \emph{all objects} (all images with segmentation masks) and \emph{small objects} (images whose ground-truth segments cover at most 25\% of the image area). Best results are in bold; second-best are underlined.}
	\label{tab:wsol-quantitative}
	\begin{tabular}{p{4.5cm}cc}
		\toprule   & 
        \multicolumn{2}{c}{PxAP~\cite{pxAPwsol}}\\
        \cmidrule{2-3}
        Method & \makecell{all\\objects} & \makecell{small\\objects}
    \\
		\midrule 
		CAM \cite{CAMBack}  \journalf{CVPR 2024} & 0.819 & 0.677  \\
		BAS \cite{BAS}  \journalf{IJCV 2024} & 0.824 & 0.667 \\
		SAT \cite{SAT_ICCV}  \journalf{ICCV 2023} & \textbf{0.869} & 0.603 \\
		CDTR \cite{CDTR_journal}    \journalf{TPAMI 2025}  & \underline{0.854} & \underline{0.714} \\
        B-cos + blur \cite{Bohle2024} \journalf{TPAMI 2024}  & 0.804 & 0.692 \\
        Consequent-LRP + blur \textbf{(ours)} & 0.819 & \textbf{0.740} \\
		\bottomrule
	\end{tabular}
\end{table}

Quantitative results are reported in Table~\ref{tab:wsol-quantitative} (first column). Task-specific WSOL baselines such as SAT and CDTR lead the benchmark, which is consistent with their explicit spatial coverage capabilities, whereas XAI-based methods focus on object-discriminative parts, as already seen qualitatively in Fig.~\ref{fig:wsol_comparison}. However, when we restrict our evaluation to the localization of small objects---which we define as images with ground-truth segments covering at most 25\% of the image area (Table~\ref{tab:wsol-quantitative}, second column)---Consequent-LRP notably emerges as the top performer, surpassing all WSOL baselines. This confirms the qualitative observations above, namely that Consequent-LRP is particularly effective at localizing compact targets and suppressing large backgrounds.

Overall, these results demonstrate clear complementarity between established WSOL baselines and Consequent-LRP, with the former offering dedicated spatial modeling capabilities and the latter providing a novel mechanism for suppressing spurious contextual cues that is particularly effective for large backgrounds. Furthermore, unlike end-to-end WSOL methods, Consequent-LRP operates post-hoc on existing pretrained models. Consequently, its localization performance is tied to the quality of the underlying representations and LRP propagation rules---and naturally stands to benefit from continued advances in pretrained backbone models.

\section{Application to Scalable Model Auditing}
\label{section:auditing}

\begin{figure*}[t!]
\centering

\parbox{.32\linewidth}{\sffamily \small \textbf{A} \footnotesize ~Auditing workflow}
\hfill
\parbox{.66\linewidth}{\sffamily \small \textbf{B} \footnotesize ~ Application to auditing the CLIP-ResNet-50 model}

\smallskip

\begin{minipage}[c]{.32\linewidth}
    \centering
    \includegraphics[width=\linewidth]{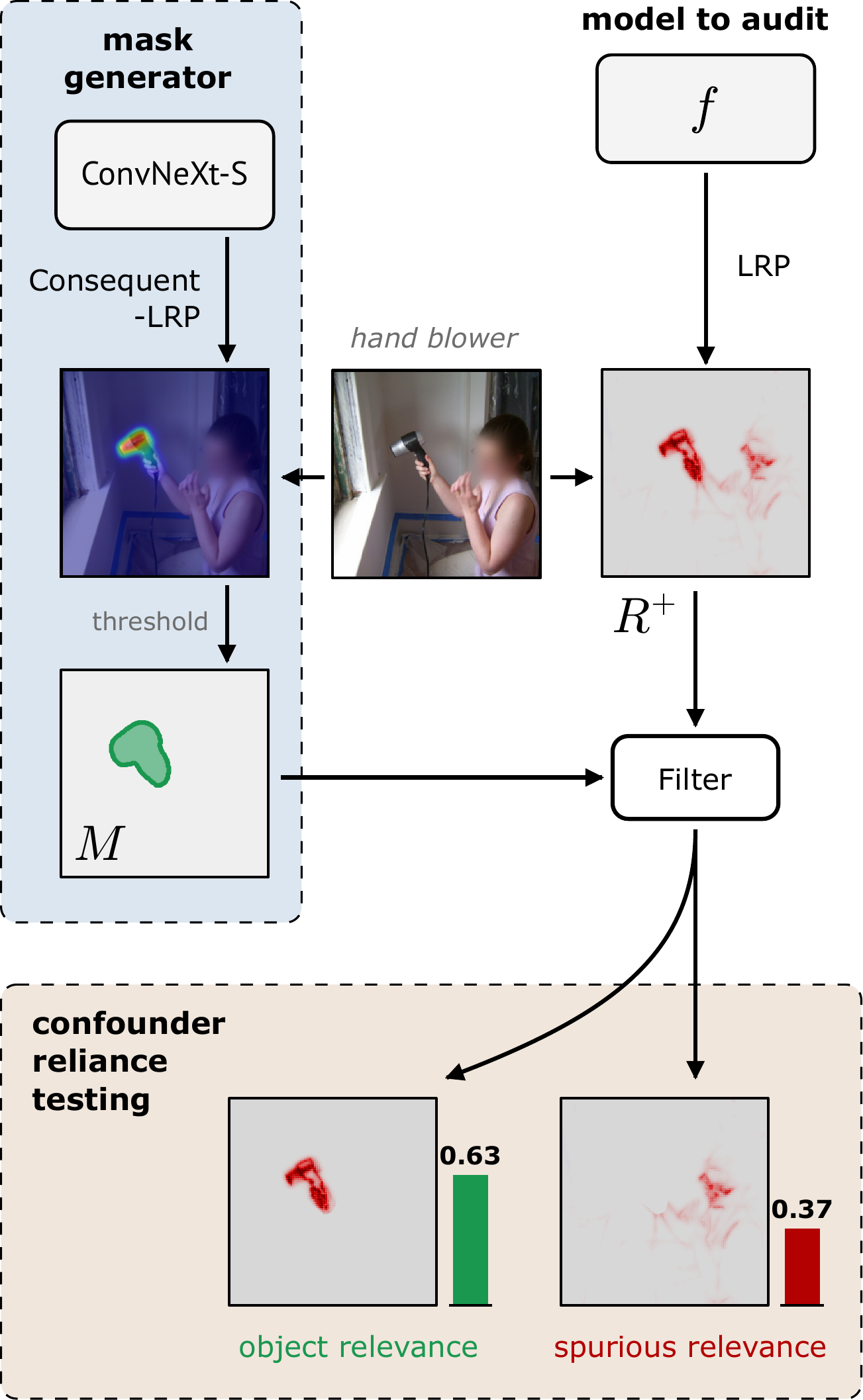}
\end{minipage}\hfill
\begin{minipage}[c]{.66\linewidth}
    \includegraphics[width=\linewidth]{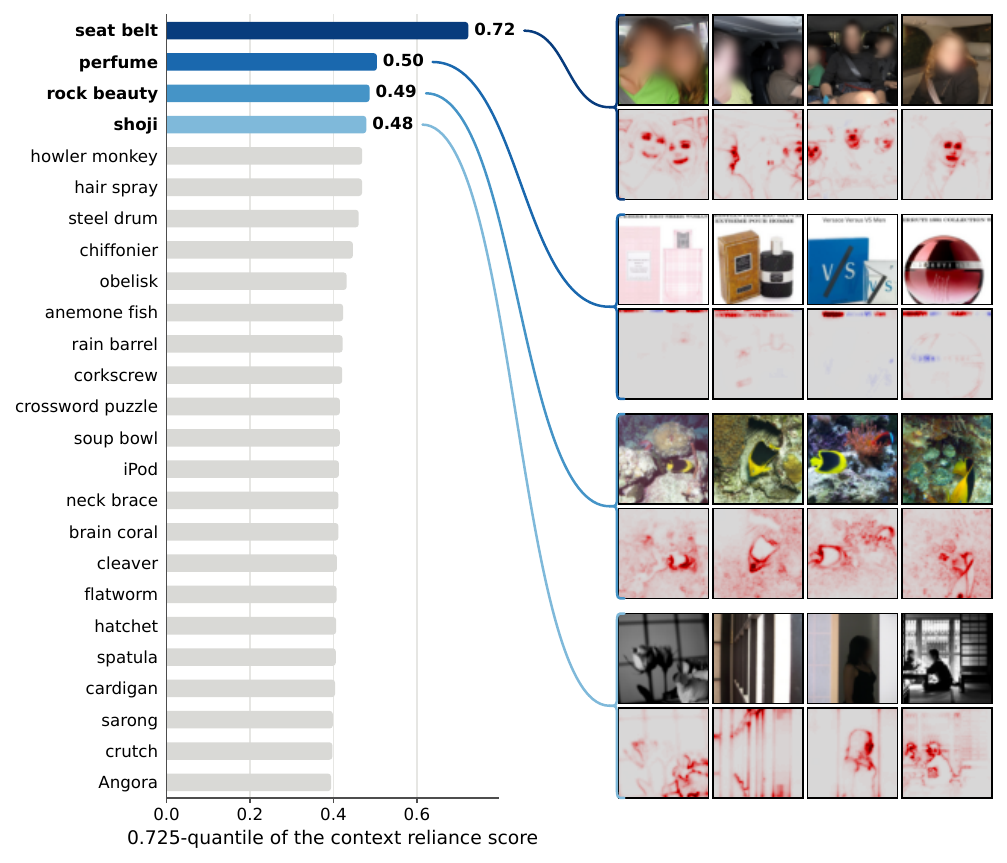}
\end{minipage}
\caption{Finding Clever-Hans strategies of a CLIP-ResNet-50 with Consequent-LRP. \textbf{A} Auditing workflow, where masks generated via Consequent-LRP disentangle the decision strategy of any investigated model into object-related and spurious components. \textbf{B} Application to auditing CLIP-ResNet-50: per-class 0.725-quantiles of the context-reliance score $1-\mathrm{RMA}$ for the $25$ highest-ranked classes, alongside exemplary inputs and corresponding LRP heatmaps of the highest-ranked instances for the four most confounded classes, revealing the nature of the detected spurious signals. Faces in the input images are blurred for display purposes only.}
\label{fig:use_case_histogram}
\end{figure*}

In this application showcase, we demonstrate that the object grounding capabilities of Consequent-LRP can be leveraged beyond the analysis of input--class associations to a model-auditing scenario. Specifically, we propose a pipeline in which Consequent-LRP acts as a spatial mask generator, providing proxy ground-truth localizations that can be used to analyze the decision strategy of any ML model. While existing auditing approaches typically rely on human inspection of attribution clusters (SpRAy~\cite{lapuschkin-ncomm19}), latent components (Neural PCA~\cite{Neuhaus2023NeuralPCA}), or concept prototypes (PCX~\cite{Dreyer2024PCX}), or require an external segmentation model~\cite{Agarwal2026}, our pipeline derives object-evidence masks directly from pretrained classifier representations—enabling autonomous auditing with minimal supervision.
As illustrated in Fig.~\ref{fig:use_case_histogram} (A), our auditing pipeline integrates three components:
\begin{enumerate}
    \item \textbf{Audited model:} The model $f$ under evaluation, which may rely on confounders, and for whose predictions we compute an LRP explanation $R$ for each instance $\bx$.
    \item \textbf{Mask generator:} A high-RRA model/attribution pair (here, ConvNeXt-S with Consequent-LRP), which produces binary class-evidence masks $M$ via pixel-wise grounding followed by binarization at a threshold $\eta$ selected on a small calibration set.
    \item \textbf{Scoring module:} A module that evaluates the audited model's heatmaps $R$ and flags an instance as ``potentially confounded'' if its Relevance Mass Accuracy~\cite{Arras_etal_RRA}
    \begin{equation}
        \mathrm{RMA} = \frac{\langle R^+, M \rangle}{\langle R^+, 1 \rangle}
        \label{eq:test_statistic}
    \end{equation}
    falls below a threshold $\theta$, which can be adjusted post hoc to achieve a suitable precision--recall trade-off.
\end{enumerate}
To set the masking threshold $\eta$, we construct a small calibration set of $300$ randomly selected images with ground-truth segmentation masks. We first obtain reference binary labels by evaluating Eq.~\eqref{eq:test_statistic} using the ground-truth masks together with the heatmaps of the audited model and applying a reference RMA threshold of $\theta = 0.7$. Evaluating the RMA scores associated with the actual predicted masks against these reference labels, we select the masking threshold $\eta$ that maximizes average precision (AP) on this calibration set.

As a practical use case, we now consider auditing a CLIP-ResNet-50 model, whose class predictions are obtained by passing the input image and the target label through CLIP's respective encoders and computing the image--label cosine similarity in the embedding space. We execute our pipeline on 49,085 ImageNet validation samples (i.e.\ excluding the 300 images used for calibration but also 615 of the remaining images whose largest bounding box covers less than 1\% of the image area).

The quantity $1-\mathrm{RMA}$ (cf. Eq.~\eqref{eq:test_statistic}), i.e., the share of positive relevance that falls outside the predicted object mask, serves as an estimate of an instance's context reliance. Fig.~\ref{fig:use_case_histogram} (B) shows the 25 classes with the highest 0.725-quantile of this estimate (after excluding three classes with fewer than 20 images). For these classes, the cosine similarities of more than a quarter of the instances may be strongly influenced by spurious or contextual cues. 
For the four most confounded classes, we depict the images and corresponding LRP heatmaps for the highest-ranked instances in each class according to our detection criterion. The \emph{seat belt} class accounts for the largest quantile, with the cosine-similarity output score strongly driven by facial features while nearly suppressing the actual class consequent (i.e., the seat belt itself). This dominance of specific features in CLIP-derived predictions aligns with previous findings by~\cite{Zhang2024, Kauffmann2025}, who associate this behavior with imbalances in the representation and the underlying training objective.

Our key methodological contribution is providing a fully automated framework to uncover and map such spurious behaviors at scale. Whereas prior attribution studies highlighted the human--fish artifact on specific classes such as \emph{coho}~\cite{Kauffmann2025}, our method broadens this finding across the entire label space by uncovering classes such as \emph{seat belt} where the effect is even more pronounced. It also reveals other classes largely dominated by spurious features, including \emph{perfume}, where textual artifacts dominate the prediction; \emph{rock beauty}, where the surrounding coral reef background dominates; and \emph{shoji}, where faces or flowers rather than the sliding door itself provide the strongest evidence. These results consolidate and extend an already broad body of evidence on context reliance in CLIP models~(e.g.,~\cite{Wang2024, An2024, Bleeker2024, Agarwal2026}).

Overall, these results demonstrate that pairing Consequent-LRP with a high-performing reference classifier yields a powerful auditing tool that goes beyond aggregate performance metrics, automatically revealing reliance on confounding cues and non-robust decision strategies in any investigated model.

\section{Conclusion}

Localizing visual evidence is a core task in machine learning and computer vision with wide-ranging applications, yet it remains challenging due to spurious or contextual confounders. We proposed Consequent-LRP, an XAI-based method that starts from a simple logical premise ($\text{class} \implies \text{object}$) and operationalizes it into a principled subspace optimization and attribution framework for confounder-free visual grounding.

Our experiments demonstrate that Consequent-LRP substantially advances visual grounding, achieving marked localization gains over established XAI baselines across diverse vision benchmarks. Moreover, with minimal post-processing, the method transfers effectively to weakly supervised object localization (WSOL), outperforming dedicated WSOL baselines on small objects by suppressing surrounding background clutter. Crucially, our approach requires neither architectural modifications nor model retraining. Instead, it inherits the rich representations of modern vision backbones and foundation models---such as ConvNeXt, ViT, and CLIP---alongside established LRP attribution pipelines, converting them post hoc into flexible and efficient tools for fine-grained visual grounding and downstream tasks such as scalable model auditing.

\medskip

\noindent \textit{Limitations}~~Our framework technically relies on enforcing the implication $\text{class} \implies \text{object}$ empirically across data under the assumption of a compact, low-dimensional consequent. This reliance leads to two practical limitations: (1) when a class is polymorphic or disjunctive---such as broad super-categories (e.g., \emph{vehicle}) or multi-subtype pathologies---no single object persists globally, which can create diffuse and statistically intractable subspaces that are less capable of separating object features from confounders; and (2) if a spurious confounder co-occurs invariantly with the target class across the entire dataset, it satisfies the empirical implication alongside the true object and cannot be separated without external intervention.

\medskip

\noindent \textit{Future Work}~~Promising directions for future research directly address these two limitations. First, extending the logical framework from single-object implications to disjunctive or compositional consequents (e.g., $\text{class} \implies \text{object}_A \lor \text{object}_B$) would enable confounder-free grounding for polymorphic super-categories and multi-subtype classes. Second, pairing Consequent-LRP with minimal human-in-the-loop guidance---where an expert annotates the few residual spurious patterns in the explanations---could resolve the remaining edge case of invariant, dataset-wide confounders and align the extracted subspaces with the true class features.

\section*{Acknowledgment}

This work was funded by the German Ministry of Research, Technology and Space as BIFOLD\,--\,Berlin Institute for the Foundations of Learning and Data (ref.\ BIFOLD26B). G.M.\ is supported by the Einstein Center for Early Disease Interception (EC-EDI). During the preparation of this manuscript, the authors used Gemini 4.0 and Claude Opus 5.5 to assist with language editing and grammar refinement. After using these tools, the authors thoroughly reviewed, verified, and edited the content as needed and take full responsibility for the accuracy, originality, and integrity of the published article.

\bibliographystyle{IEEEtran}
\bibliography{literature}



\section*{Supplementary material}

# Confounder-Free Visual Grounding by Attributing Object Consequents Rather than Class Logits

(SUPPLEMENTARY MATERIAL)

Manuel Welte, Andreas Lutz, Farnoush Rezaei Jafari, and Grégoire Montavon

## SUPPLEMENTARY NOTE A. TRAINING RSNA MODELS

We fine-tuned ImageNet-pretrained ResNet-18, ResNet-34, and VGG-16 models for binary lung-opacity classification on the RSNA Pneumonia Detection Challenge dataset [1]. We used the predefined Stage-2 partitions, comprising 26,684 development images (6,012 positive and 20,672 negative) and 3,000 held-out test images. For model selection, we performed stratified five-fold cross-validation on the development set, using identical image-level splits across architectures with a fixed random seed. For each architecture, we selected the configuration achieving the highest mean validation AUROC across the five folds. The selected configurations and their held-out test performance are summarized in Table SA1.

TABLE SA1
SELECTED TRAINING CONFIGURATIONS AND HELD-OUT TEST AUROC OF THE RSNA CLASSIFIERS AT $224 \times 224$ RESOLUTION.

| Model | Epochs | CLAHE | AUROC |
| --- | --- | --- | --- |
| ResNet-18 | 6 | 0.4 | 0.9132 |
| ResNet-34 | 7 | – | 0.9157 |
| VGG-16 | 9 | – | 0.9162 |

Chest radiographs were intensity-clipped to the 0.5th and 99.5th percentiles and linearly rescaled to the 8-bit grayscale intensity range. Images were subsequently resized to $224 \times 224$ pixels, replicated across three channels, and normalized using ImageNet statistics. During training, data augmentation comprised random horizontal flipping ($p = 0.5$), rotations of up to $\pm 10^\circ$, random scaling by factors between $0.8$ and $1.2$, and brightness and contrast perturbations of magnitude $0.1$. Contrast-limited adaptive histogram equalization (CLAHE) was additionally applied with probability $0.4$ for ResNet-18.

The classification heads were replaced with two-output layers, and all model parameters were fine-tuned. Optimization employed AdamW with weight decay $10^{-4}$ and an effective batch size of 32. Class imbalance was addressed using weighted cross-entropy, with each class assigned a weight equal to the total number of training samples divided by twice the number of samples in that class. During cross-validation, models were trained for up to 30 epochs, with early stopping after seven epochs without improvement and learning-rate reduction upon a validation AUROC plateau.

For final evaluation, the selected configurations were reinitialized from ImageNet-pretrained weights and trained on the complete development set using a fixed learning rate of $5 \times 10^{-5}$. The training duration was determined by the median epoch achieving the highest validation AUROC across the five folds, without further validation or early stopping.

## SUPPLEMENTARY NOTE B. DETAILS REGARDING XAI BASELINES

In this section, we describe implementation details and hyperparameter choices of the gradient-based methods Gradient×Input (G×I), Integrated Gradients (IntGrad) [2], SmoothGrad [3], Grad-CAM [4], and Finer-CAM [5], as well as of the LRP-based methods LRP [6], [7], Pruned-LRP [8], and the proposed Consequent-LRP.

### *A. Implementation Details & Post-processing*

We provide our own implementation of LRP and supplement it with code from the official Pruned-LRP repository. We build on the Zennit [9] code for G×I, IntGrad, and SmoothGrad. For the CAM-based methods, we employ the pytorch-grad-cam library [10].

For ViT models, we compute G×I, IntGrad, SmoothGrad, and LRP-based explanations at the token-level, i.e., we attribute with respect to the sum of the initial patch embedding and the positional embedding. As a consequence of attributing internal representations, heatmaps produced for ViT or by the CAM-based methods require upsampling to match the input size, which is achieved via bilinear interpolation. We consider pixel-level heatmaps for the methods not based on CAM when explaining the CNN-based models.

To reduce the heatmaps produced by IntGrad, G×I, and the LRP-based methods to two dimensions, we sum attribution scores over the channel dimension. For IntGrad and G×I, we take the absolute value of these sums, while using the signed scores for the LRP-based methods. For SmoothGrad, we follow common practice by reducing the channel dimension via $\ell_1$-norm pooling.

### *B. Hyperparameters of Gradient-Based XAI Baselines*

For IntGrad, we employ the dataset mean (i.e., $\mathbf{0}$ in normalized image space) as the baseline and use 20 gradient steps to approximate the path integral. Following the Zennit [9] implementation for SmoothGrad, we average the gradients of our original input and of 19 additional inputs perturbed with zero-mean Gaussian noise. The standard deviation is set according to [3], with $\sigma = 0.1\,(x_{\max} - x_{\min})$, and where $x_{\max}$ and $x_{\min}$ are the maximum and minimum of the (normalized) input image. Grad-CAM and Finer-CAM

attributions are computed for the last spatial feature map ($7 \times 7$) in CNNs (i.e., right before the spatial pooling operations), and for the ($14 \times 14$) patch tokens after the first LayerNorm of the last block in ViTs. We set the comparison strength parameter $\alpha$ of Finer-CAM to 1.0, and contrast the ground-truth class logit with up to three reference-class logits, depending on the number of available classes.

### *C. Parameters of LRP-Based Methods*

The same LRP rules and hyperparameters are applied to vanilla LRP, Pruned-LRP [8], and our Consequent-LRP.

*a) LRP rules for ViT and ConvNeXt:* We apply the LRP-$\gamma$ rule to all linear layers inside the MLP blocks and the LRP-$0$ rule to the linear layer of the classification head. We explain LayerNorm and GELU layers using the rules of [11] and [12], respectively.

To explain self-attention in ViTs, we use the AH rule proposed in [11], which treats the attention weights as constant at explanation time. The linear projection at the end of each self-attention block is explained using LRP-$\gamma$, while the value projection is explained using LRP-$0$.

For ConvNeXt, we apply LRP-$\gamma$ to the depth-wise convolutions and LRP-$0$ to the downsampling convolutions. The stem is explained using the LRP-flat rule.

*b) LRP rules for VGG-16 and ResNets:* We use the LRP-$0$ rule for linear layers and the LRP-$\gamma$ rule for convolutional layers. The initial convolution, which acts directly on the pixels, is explained using the z-box rule. For the ResNet-based models, we merge the batch normalization parameters into the weights and biases of the preceding convolutional layers. This keeps the network functionally equivalent and has been shown to improve the quality of explanations [13].

To explain the attention pooling operation, which is unique to CLIP-ResNet-50, we proceed similarly to the AH rule [11] applied to self-attention in ViTs. In attention pooling, every head computes dynamic weights $w_t(\boldsymbol{x}) \in (0, 1)$ for each spatial position $t$ and a prepended mean token. These weights are used to pool over the spatial dimensions and the mean token via a linear combination of value embeddings. At explanation time, we treat the weights $w_t(\boldsymbol{x})$ as constant using PyTorch's `.detach()` operation, and apply the LRP-$0$ rule to the resulting linear map. Although this generally yields explanations of high perceived quality, we observed an instance- and class-agnostic artifact in the bottom-right corner of the heatmaps. We found that setting the attention weights assigned to the bottom-right spatial position to 0 in every head during the backward pass alleviates this issue.

*c) Selecting the $\gamma$ parameter:* The set of rules described above requires the selection of a single hyperparameter, namely $\gamma$ for the LRP-$\gamma$ rule, which we specified empirically by assessing the visual plausibility of the heatmaps. The values of $\gamma$ used for each model are listed in Table SB1.

## Supplementary Note C. Consequent-LRP Configurations per Architecture

*a) VGG-16:* We insert virtual layers after the ReLUs of the last three convolutions, which constitute the fifth computational stage of the network.

TABLE SB1
Values of $\gamma$ used for each model during our experimental evaluation.

| Dataset | Model(s) | $\gamma$ |
|---|---|---|
| ImageNet | VGG-16, ResNet-18/34, ConvNeXt-T/S, ViT-S/B | 0.5 |
| | CLIP-ResNet-50 | 2.0 |
| RSNA | VGG-16, ResNet-18/34 | 50.0 |

TABLE SC1
Placement of the virtual layers of Consequent-LRP. Numbers in parentheses: blocks per stage. $\mathcal{F}$ / $\mathcal{S}$: inputs of the feature-extraction and shortcut branches (Eq. (SC1)); $\text{conv}_1$: after the first convolution and batch normalization; down: after the downsampling in the shortcut (once per model); MLP: after the second linear layer of the MLP.

| Model | Blocks | Virtual layers |
|---|---|---|
| VGG-16 | stage 5 (3) | after ReLU |
| ResNet-18 | stage 4 (2) | $\mathcal{F}$, $\mathcal{S}$, down |
| ResNet-34 | stage 4 (3) | $\mathcal{F}$, $\mathcal{S}$, down |
| CLIP-ResNet-50 | stage 4 (3) | $\mathcal{F}$, $\mathcal{S}$, $\text{conv}_1$, down |
| ConvNeXt-T | stage 3 (9) | MLP |
| | stage 4 (3) | $\mathcal{F}$, $\mathcal{S}$, MLP |
| ConvNeXt-S | stage 3 (27) | MLP |
| | stage 4 (3) | $\mathcal{F}$, $\mathcal{S}$, MLP |
| ViT-S/B | blocks 6–12 | $\mathcal{F}$, $\mathcal{S}$, MLP |

*b) Residual architectures:* All other models consist of residual blocks of the form

$$\boldsymbol{a}_{l+1} = \sigma\big(g_{l,\mathcal{F}}(\boldsymbol{a}_l) + g_{l,\mathcal{S}}(\boldsymbol{a}_l)\big), \tag{SC1}$$

where $g_{l,\mathcal{F}}$ and $g_{l,\mathcal{S}}$ are the feature-extraction and shortcut branches, and $\sigma$ is an optional non-linearity or the identity. As described in the main paper, we treat the inputs of the two branches as distinct edges of the computational graph, i.e., as identical copies $\boldsymbol{a}_{l,\mathcal{F}}$ and $\boldsymbol{a}_{l,\mathcal{S}}$ of $\boldsymbol{a}_l$, and insert a virtual layer on each, in every block of the final stage (ResNets, ConvNeXt) or in the last seven blocks (ViT). Their subspaces are constructed from the gradients with respect to $\boldsymbol{a}_{l,\mathcal{F}}$ and $\boldsymbol{a}_{l,\mathcal{S}}$. These gradients generally differ, even though the copies are identical in value. Depending on the architecture, we add further virtual layers within the blocks:

- **ResNets** (ResNet-18/34, CLIP-ResNet-50): after the downsampling (consisting of convolution and batch normalization) in the shortcut of the final stage; after the first sequence of convolution and batch normalization of each block of the final stage (only in CLIP-ResNet-50, motivated by the increased depth of the blocks).
- **ConvNeXt**: after the second linear layer of the MLP of each block in the last *two* stages.
- **ViT**: we only modify the MLP sub-blocks, which follow Eq. (SC1) with LayerNorm followed by the MLP as $g_{\mathcal{F}}$ and the identity function as $g_{\mathcal{S}}$; as in ConvNeXt, we add a virtual layer after the second linear layer of the MLP.

Table SC1 summarizes the configurations.

## Supplementary Note D. Additional Details of the WSOL Comparison

For our comparison of Consequent-LRP on a pretrained ConvNeXt-S model with WSOL baselines and self-interpretable B-cos models, we use the widely adopted PxAP [14] metric. To evaluate PxAP, we first pre-process the continuous heatmaps $R \in \mathbb{R}^d$ by rectifying $R \mapsto R^+$ and min-max normalizing them, obtaining $R^\star \in [0, 1]^d$. Given the associated ground-truth segments, the metric is then given as

$$\mathrm{PxAP} = \sum_{\ell} \mathrm{PxPrec}(\tau_\ell) \left( \mathrm{PxRec}(\tau_\ell) - \mathrm{PxRec}(\tau_{\ell-1}) \right), \tag{SD1}$$

where $\mathrm{PxPrec}(\tau)$ and $\mathrm{PxRec}(\tau)$ denote precision and recall of the binary masks obtained by thresholding $R^\star \geq \tau$. Precision and recall are computed across all pixels in the dataset (i.e., across instances). The evaluated threshold grid is given by $\tau_\ell = 0.95 - 0.01\,\ell$ for $\ell = 0, \ldots, 90$, complemented by the endpoints $\tau_{-1} := 1.01$, at which no pixel is selected ($\mathrm{PxRec}(\tau_{-1}) = 0$), and $\tau_{91} := 0$, at which every pixel is selected ($\mathrm{PxRec}(\tau_{91}) = 1$). Apart from the endpoints, we explicitly exclude thresholds below 0.05 or above 0.95 so as not to reward extremely sparse or dense heatmaps. Heatmaps of Consequent-LRP and B-cos are smoothed by a Gaussian blur with $\sigma = 4$ (before rectification and min-max normalization). Furthermore, as in the main experiments, ground-truth segments are dilated by 5 pixels.

We evaluate multiple CAM [15] and B-cos [16] backbones from the ConvNeXt family, and report results for the backbone with the highest PxAP. For CAM, we test the ConvNeXt-T/S/B variants. Based on the availability of pretrained models, we test the ConvNeXt-T/B backbones (without batch normalization) for B-cos.

For BAS [17], SAT [18], and CDTR [19], we use the authors' released ImageNet checkpoints (BAS: ResNet-50; SAT and CDTR: DeiT-S) and compute PxAP on the continuous localization maps for the ground-truth class.



\end{document}